\documentclass[conference,9pt]{IEEEtran}
\usepackage{iftex}
\ifXeTeX
  \usepackage[T1]{fontenc}
  \usepackage{times}
\fi
\usepackage{amsmath,amssymb}
\usepackage{booktabs}
\usepackage{graphicx}
\usepackage{cite}
\usepackage{xcolor}
\usepackage{tikz}
\usetikzlibrary{arrows.meta,patterns,calc,positioning}
\usepackage{microtype}
\usepackage{url}

\newcommand{\fc}{FC-VJP}                  
\newcommand{\x}{$\times$}
\newtheorem{proposition}{Proposition}

\definecolor{cctx}{RGB}{120,150,200}
\definecolor{cact}{RGB}{240,170,90}
\definecolor{cbwd}{RGB}{200,70,70}
\definecolor{cpre}{RGB}{190,190,190}

\definecolor{yescolor}{HTML}{197B50}
\definecolor{nocolor}{HTML}{A6423A}
\newcommand{\markcell}[1]{\tikz[baseline=0pt,x=1pt,y=1pt]{%
  \path[use as bounding box] (-5,-1) rectangle (5,9);
  \begin{pgfinterruptboundingbox}#1\end{pgfinterruptboundingbox}}}
\newcommand{\yes}{\markcell{\draw[yescolor,line width=1.05pt,line cap=round,line join=round] (-3.5,4)--(-1.1,1.5)--(3.5,7.0);}}
\newcommand{\no}{\markcell{\draw[nocolor,line width=.82pt,line cap=round] (-2.85,1.15)--(2.85,6.85) (-2.85,6.85)--(2.85,1.15);}}

\makeatletter
\newcommand{\localcaption}[1]{\def\@captype{#1}\caption}
\makeatother
\makeatletter
\newcommand{\compactsub}{\@startsection{subsection}{2}{\z@}{1.4ex plus .4ex minus .2ex}{-.58em}{\normalfont\normalsize\itshape}}
\makeatother
\ifPDFTeX
\fi
\begin{document}

\title{SwiftRTC: Accelerating Real-Time Chunking\\in World Action Models Without Retraining}
\author{\IEEEauthorblockN{\large \raisebox{1.47pt}[\height][\depth]{Jiaming Tan,\quad Guodong Lv,\quad Yixing Zhang,\quad Xiangrui Wang,\quad
Daquan Zhou\textsuperscript{*},\quad Yuchao Yang\textsuperscript{*},\quad Yuqi Su\textsuperscript{*}}}
\IEEEauthorblockA{\large Peking University\\[3pt]
\footnotesize\textsuperscript{*}Corresponding authors\\[-10pt]}}
\maketitle
\suppressfloats[t]

\begin{abstract}
Training-time real-time chunking (RTC) incurs computational and time overhead, while inference-time RTC adds guidance latency. SwiftRTC preserves the original RTC update on existing world action models (WAMs) without retraining. AutoAct identifies action-independent context, frozen-context VJP (FC-VJP) restricts attention backpropagation to action queries, and cross-step overlap (XSO) executes the next video step concurrently with the current action update. Across OpenWAM, Phoenix-MWA, Flex-$\pi$ and EWAM, SwiftRTC accelerates CUDA-graph-optimized RTC by 1.71--2.40$\times$ on RTX PRO 6000 and H800 GPUs, with bitwise agreement in deterministic FP32 reference tests. On a dual-arm AgileX PiPER robot at 30\,Hz, SwiftRTC achieved a conveyor grasping success rate of 86.7\% on the same Phoenix-MWA checkpoint, versus 53.3\% for naive async and 13.3\% for inference-time RTC.
\end{abstract}


\section{Introduction}
\begin{figure}[t]
\centering
\begingroup
\makeatletter
\ifdefined\Gread@transgrouptrue
  \let\Gread@transgrouptrue\Gread@transgroupfalse
\fi
\makeatother
\includegraphics[width=\columnwidth]{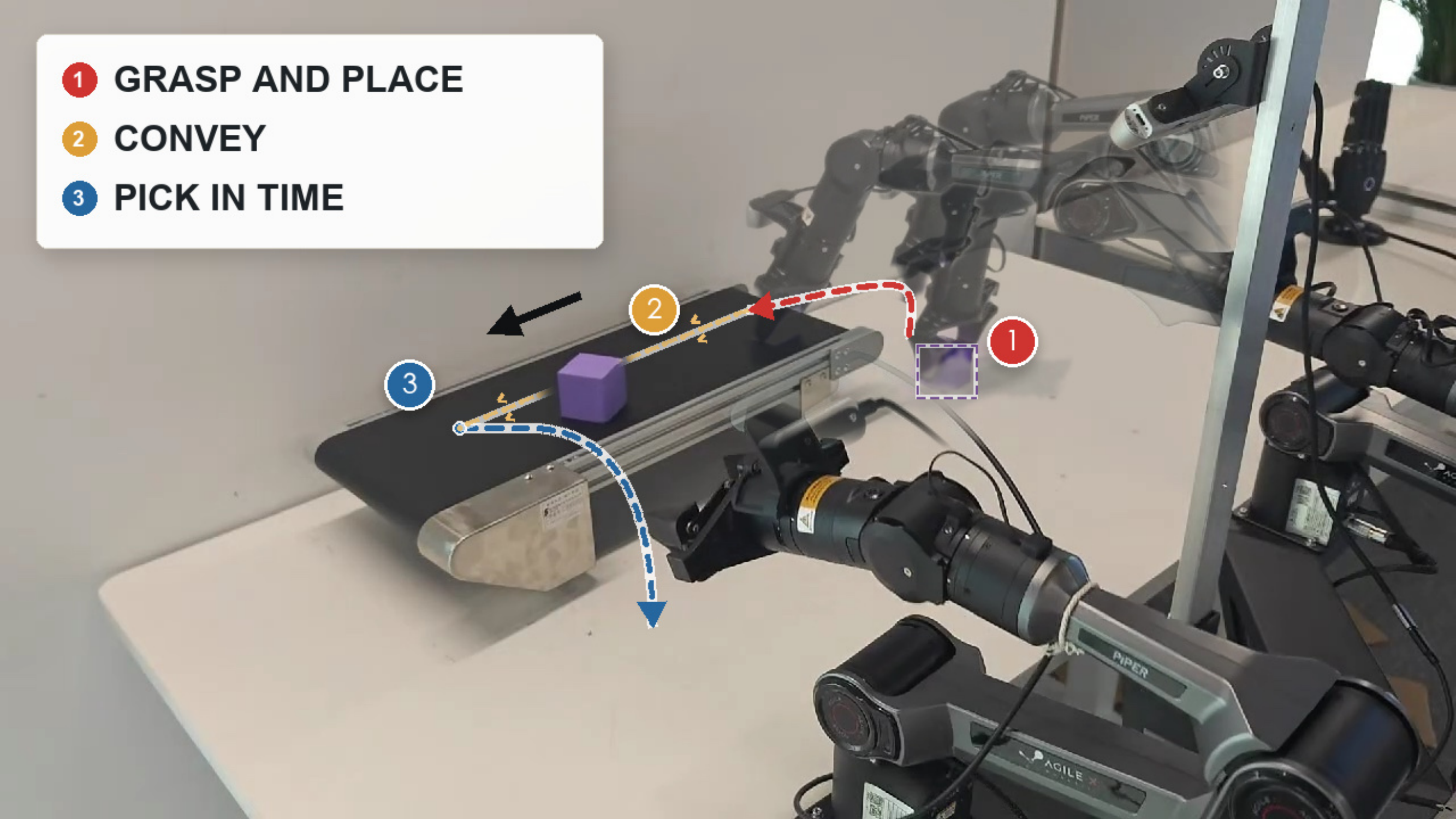}
\endgroup
\caption{Conveyor handover task on our dual-arm robot with two 6-DoF AgileX PiPER arms. One arm places a block on the belt and the other needs to pick it up in time.}
\label{fig:task}
\par\medskip
\begingroup
\centering
\localcaption{table}{Total training budgets reported for prefix-conditioned policies and ordinary task fine-tuning.}
\label{tab:traincost}
\footnotesize
\setlength{\tabcolsep}{3pt}
\begin{tabular}{@{}lll@{}}
\toprule
Policy & Training budget & Reported setting \\
\midrule
\multicolumn{3}{@{}l}{\emph{Prefix-conditioned training}} \\
$\pi_{0.6}$~\cite{rtctrain} & 8,000 steps & Batch 512 \\
Phoenix-MWA~\cite{phoenix} & 20,000-step cap & BF16 RTC recipe \\
InternW0-$\Delta$~\cite{internw0} & 10--100 epochs$^{a}$ & Batch 16 \\
\midrule
\multicolumn{3}{@{}l}{\emph{Ordinary task fine-tuning}} \\
$\pi_{0.5}$ (real world)~\cite{rtc} & $\sim$24\,h per run & 8 H100 GPUs \\
EWAM (RoboTwin)~\cite{ewam} & 20k / 60k steps$^{b}$ & 16 / 32 GPUs \\
\bottomrule
\end{tabular}\par
\smallskip
\parbox{\columnwidth}{\scriptsize $^{a}$InternW0-$\Delta$ reports 10 epochs on gripper tasks and 50 or 100 on dexterous-hand tasks. $^{b}$Clean-to-random / in-domain.}
\endgroup
\end{figure}

\looseness=-1 Embodied intelligence thinks while it moves. On a conveyor, as shown in Fig.~\ref{fig:task}, one arm places a block on the belt and the other grasps it before it leaves reach. Executing one action chunk while generating the next keeps the robot moving, but a discontinuity at the chunk boundary can disrupt the grasp~\cite{rtc}. Smooth asynchronous execution therefore requires the next chunk to remain consistent with actions already committed for execution.

\begin{figure*}[!t]
\centering
\includegraphics[width=\textwidth]{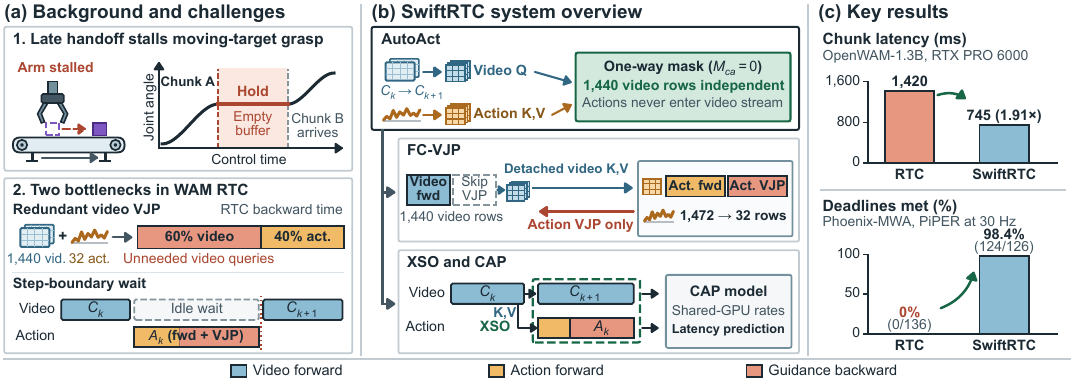}
\caption{Overview of SwiftRTC. (a) Late chunk handoff and RTC bottlenecks. (b) AutoAct, FC-VJP and XSO. (c) RTC~\cite{rtc} and SwiftRTC on OpenWAM-1.3B~\cite{openwam} and Phoenix-MWA~\cite{phoenix}. PiPER results use the same runs without blending as Fig.~\ref{fig:norm}.}
\label{fig:timeline}
\end{figure*}

\looseness=-1 Black et al.~\cite{rtc} introduced real-time chunking (RTC) to reconcile successive chunks without retraining. At each denoising step, a vector--Jacobian product (VJP) guides the new chunk toward the unexecuted portion of the previous chunk, weighting committed actions most heavily. On a 10\,Hz bimanual robot, the Motubrain team found that this guidance roughly halved translational RMS jerk across three tasks relative to direct asynchronous switching, but latency limited performance on a moving-target task~\cite{motubrain}. On an RTX~4090, RTC raises $\pi_{0.5}$ latency from 76 to 97\,ms. The five denoising steps alone increase from 14 to 35\,ms~\cite{rtc}. Training-time RTC avoids this overhead by learning to continue a committed action prefix. Black et al.~\cite{rtctrain} fine-tuned their $\pi_{0.6}$ policies for 8,000 steps at batch size 512.

Hiraoka et al.~\cite{hiraoka} showed that omitting the Jacobian from RTC can reduce inference latency at the expense of task success. We investigate how to reduce this latency while preserving the original Jacobian-based guidance.

\looseness=1 In world action models (WAMs), the cost of the backward pass depends on how video and action tokens interact. The denoiser updates both streams at each step, and the action prediction depends on the current video features~\cite{openwam,phoenix,flexpi,ewam}. Joint RTC backpropagates through both streams of the denoiser, even though it needs derivatives only with respect to the action inputs. OpenWAM, for example, processes 1,440 video tokens alongside 32 action tokens and spends 60\% of backward time on the video branch. Adapting existing checkpoints through training is also costly. Phoenix-MWA's public RTC recipe runs for up to 20,000 steps from pretrained weights~\cite{phoenix} (Table~\ref{tab:traincost}). Prefix conditioning ties training to a delay distribution, chunk horizon and control rate. A change in deployment hardware or network latency may require revalidation or retraining.

\looseness=-1 To address these challenges, we present SwiftRTC, a system that accelerates inference-time RTC on existing WAM checkpoints without retraining. It exploits the observation that video features can change at every denoising step while remaining independent of the actions being denoised. Our contributions are:

\begin{list}{\textbullet}{\setlength{\leftmargin}{0.9em}\setlength{\labelsep}{0.4em}\setlength{\itemsep}{0pt}\setlength{\parsep}{0pt}\setlength{\topsep}{3pt}}
\item \textbf{Dependency analysis.} AutoAct traces action dependence across layers and denoising steps, identifying which context rows can be held fixed during the guidance backward pass.
\item \textbf{Attention restructuring and cross-step overlap.} Frozen-context VJP (FC-VJP) splits attention by query row, so its backward kernel processes only action queries. Cross-step overlap (XSO) overlaps the remaining action backward pass with the next video step. We establish when both transformations preserve the original RTC update.
\item \textbf{Cross-GPU performance and real-time deployment.} We evaluate five configurations from four WAM families on two GPUs. SwiftRTC accelerates RTC by 1.91--2.40\x{} on RTX PRO 6000 and 1.71--2.10\x{} on H800. In RoboTwin, SwiftRTC met every OpenWAM buffer deadline with one action every 56\,ms. At 30\,Hz on dual-arm PiPER, SwiftRTC retained RTC guidance while reducing median end-to-end latency by 48.5\% (855.0 to 440.4\,ms). With the same task weights, the buffer was empty on 76.0\% of ticks with inference-time RTC and only 0.4\% with SwiftRTC.
\end{list}

\begingroup
\setlength{\abovedisplayskip}{2.5pt plus 1pt minus 1pt}
\setlength{\belowdisplayskip}{2pt plus 1pt minus 1pt}
\setlength{\jot}{1.5pt}
\setlength{\textfloatsep}{6pt plus 1pt minus 1pt}
\setlength{\dbltextfloatsep}{6pt plus 1pt minus 1pt}
\setlength{\abovedisplayshortskip}{1pt plus 2pt}
\setlength{\belowdisplayshortskip}{2pt plus 1pt minus 1pt}
\section{Background}
\subsection{Inference-time RTC}

Let \(x\) denote a noisy chunk of \(H\) future actions and \(c\) the observation. A flow policy denoises \(x\) over \(K\) steps with a decreasing noise schedule \(\sigma_0=1>\cdots>\sigma_K=0\).
At noise level \(\sigma\), the predicted velocity gives the clean-action estimate
\begin{equation}
\hat{x}_0=x-\sigma v_\theta(x,\sigma,c).
\label{eq:clean}\end{equation}

\looseness=-1 At request time, let \(s\) denote the number of control ticks since the observation that generated the current chunk (Fig.~\ref{fig:timeline}). This includes the delay before its adoption. RTC~\cite{rtc} constructs a target \(y\) by aligning the remaining \(H-s\) actions of the previous chunk with the new chunk and zero-padding the target to length \(H\). Let \(d\) be the inference delay estimated at request time, measured in controller timesteps. The weight \(W_i\) is 1 for the first \(\min(d,H-s)\) actions, decays over the remaining overlap, and is 0 beyond it. These weights are broadcast over action dimensions.
Define the weighted residual
\begin{equation}
e=W\odot(y-\hat{x}_0).
\label{eq:residual}\end{equation}
The Jacobian of the clean-action estimate with respect to the noisy action input is
\begin{equation}
J=\frac{\partial\hat{x}_0}{\partial x}
=I-\sigma\frac{\partial v_\theta}{\partial x}.
\label{eq:jacobian}\end{equation}
The chain rule maps the weighted residual back to the noisy action inputs through the vector--Jacobian product
\begin{equation}
g=J^\top e
=e-\sigma\left(\frac{\partial v_\theta}{\partial x}\right)^\top e.
\label{eq:rtc}\end{equation}

\looseness=-1 After the forward pass, RTC computes \(e\) from the clean-action estimate and the buffered target. It then uses \(e\) to seed a reverse pass from \(\hat{x}_0\) to \(x\), evaluating \(J^\top e\) once per guided step with the model weights held fixed. The Jacobian need not be formed explicitly. Using the guidance schedule \(w(\sigma)\) of~\cite{rtc}, RTC corrects the velocity and applies the Euler update:
\begin{gather}
v'=v_\theta-w(\sigma)g.
\label{eq:guided-velocity} \\
x\leftarrow x+(\sigma_{k+1}-\sigma_k)v'.
\label{eq:euler}
\end{gather}

\begin{figure*}[!t]
\centering
\begingroup
\makeatletter
\ifdefined\Gread@transgrouptrue
  \let\Gread@transgrouptrue\Gread@transgroupfalse
\fi
\makeatother
\includegraphics[width=\textwidth]{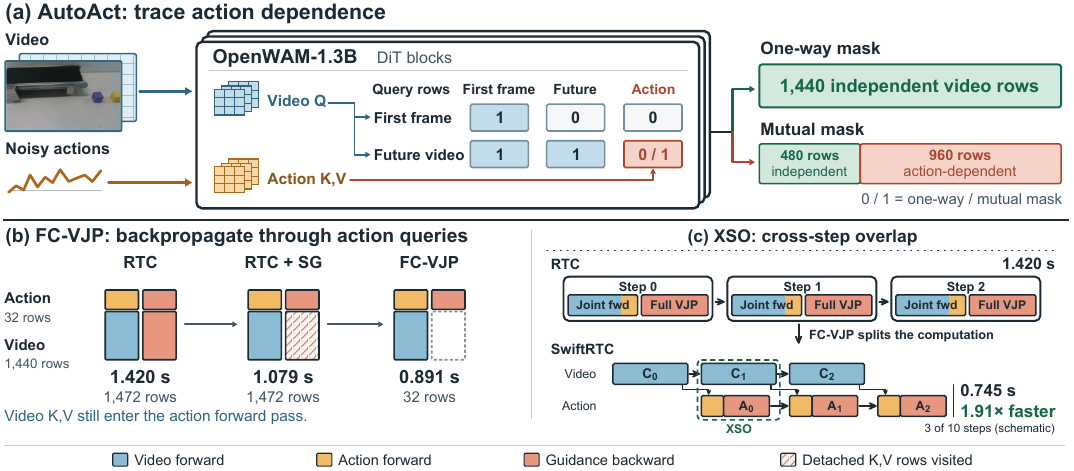}
\endgroup
\caption{SwiftRTC on OpenWAM-1.3B~\cite{openwam}. (a) AutoAct tracing action dependence under one-way and mutual masks. (b) FC-VJP restricting the backward pass to 32 action queries. (c) XSO overlapping action steps with the next video step.}
\label{fig:overview}
\end{figure*}

\subsection{Joint Attention in WAMs}

\looseness=-1 The WAMs studied here update video features alongside actions at each denoising step~\cite{openwam,phoenix,flexpi,ewam}. Within a backbone layer, joint attention concatenates context and action queries, keys, and values into \(Q=[Q^c;Q^a]\), \(K=[K^c;K^a]\) and \(V=[V^c;V^a]\). It computes
\begin{equation}
P=\operatorname{softmax}_{M}
\left(\frac{QK^\top}{\sqrt{d_h}}\right),
\qquad
O=PV,
\label{eq:attention}\end{equation}
where \(d_h\) is the head dimension and \(\operatorname{softmax}_{M}\) excludes entries blocked by the visibility mask \(M\).

Under one-way visibility, the attention weights have the block structure
\begin{equation}
P=
\begin{bmatrix}
P^{cc}&0\\
P^{ac}&P^{aa}
\end{bmatrix}.
\label{eq:block}\end{equation}
\looseness=-1 The zero upper-right block prevents context queries from reading action tokens. The lower-left block still lets action queries read context. Phoenix-MWA's released RoboTwin configuration uses this video-to-action visibility~\cite{phoenix}. In OpenWAM's from-scratch RoboTwin2.0-Full ablation, the two masks that let actions read future video features achieved 92.39\% and 92.15\% average success, versus 87.41\% and 87.63\% for the two masks that blocked this connection~\cite{openwam}.

\looseness=-1 Unlike a fixed observation prefix cached across steps~\cite{pi0}, these WAMs update their video features during denoising. If the context features are independent of \(x\), their values can influence the action prediction while their derivatives with respect to \(x\) are zero.
\looseness=-1 The reference WAM implementation packs context and action queries into a single attention call. On OpenWAM-1.3B, the backward kernel therefore processes 1,472 query rows per layer, comprising 1,440 video rows and 32 action rows. Detaching the context keys and values leaves this query layout unchanged. Section~\ref{sec:swiftrtc} shows how SwiftRTC avoids processing context-query rows during backpropagation while retaining the context keys and values read by action queries.

\section{Exploiting Action-Independent Video Context}\label{sec:swiftrtc}
\subsection{Action Independence Across Denoising Steps}

\looseness=-1 Fig.~\ref{fig:overview} illustrates the system on OpenWAM-1.3B. Equation~\eqref{eq:block} describes visibility within a single attention layer. SwiftRTC requires the video features at every layer and denoising step to remain unchanged when the guided actions change. We give sufficient conditions for this property.

\looseness=-1 Consider one inference request with fixed observation \(c\), model weights, denoising schedule, and video noise. Let \(z_k\) and \(x_k\) denote the video and action latents at step \(k\). Write \(Z^c_{k,\ell}\) and \(Z^a_{k,\ell}\) for the context and action tokens entering backbone layer \(\ell\). The initial video latent \(z_0\) depends only on the observation and video noise.

\looseness=-1 \textbf{C1. Context inputs.} The noisy actions enter the backbone through the action tokens. The context embedding depends only on the video state and the fixed conditioning inputs:
\begin{equation}
Z^c_{k,0}=E^c(z_k,\sigma_k,c).
\label{eq:context-input}\end{equation}

\textbf{C2. Attention visibility.} At every layer and denoising step, \(M_{ij}=0\) for every context query \(i\) and action key \(j\).

\looseness=-1 The context-side masks and conditioning are independent of all action inputs and RTC guidance. Outside joint attention, the backbone applies token-wise operations or reads fixed conditioning inputs. The video prediction is computed from context outputs, and the video sampler deterministically updates the video state. RTC guidance modifies only the action update.

\begin{proposition}[Action-independent video trajectory]\label{prop:independence}
\looseness=-1 Under C1 and C2 and the update rules above, any two action trajectories produce identical video latents and context features when the observation and video noise are held fixed.
\end{proposition}

\begin{IEEEproof}
\looseness=-1 Consider two executions with the same initial video latent \(z_0\) and different action inputs. Suppose their video latents agree at step \(k\). By C1, their initial context tokens agree.

Within each layer, C2 ensures that the attention output for a context query \(i\) is
\begin{equation}
O^c_{k,\ell,i}
=
\sum_{j\in\mathcal C}
P_{k,\ell,ij}\,V^c_{k,\ell,j},
\label{eq:context-row}\end{equation}
where \(\mathcal C\) is the set of context rows. Here the softmax normalizer ranges only over visible context keys. Thus, if the context tokens agree in the two executions, both the attention weights and the values in this sum agree. The remaining context operations preserve equality. Induction over the layers therefore gives identical context features, keys, values, and video predictions at step \(k\).
Let \(\hat v^c_k\) denote the video velocity prediction and \(U^c_k\) the video sampler update. Both executions advance the video state by
\begin{equation}
z_{k+1}=U^c_k\!\left(z_k,\hat v^c_k\right).
\label{eq:video-update}\end{equation}
The inputs to Eq.~\eqref{eq:video-update} agree, so the next video latents also agree. Induction over the denoising steps establishes the claim.
\IEEEQEDoff\end{IEEEproof}
In particular, for every layer \(\ell\) and every pair of denoising steps \(0\leq r\leq k\),
\begin{equation}
\frac{\partial Z^c_{k,\ell}}{\partial x_r}=0.
\label{eq:independent}\end{equation}
The context keys and values are projections of these tokens and therefore also have zero derivatives with respect to \(x_r\).
\looseness=-1 This independence has two consequences for execution. The action VJP can treat the current context keys and values as constants, and the next video step can begin before the current action update finishes. AutoAct checks these conditions for a given model.

\subsection{AutoAct: Identifying Action-Independent Context}

\looseness=-1 AutoAct identifies context rows for which it can certify the independence in Eq.~\eqref{eq:independent}. Its inputs are the model's token groups, action-dependent input rows, attention masks, and rows carried between denoising steps. Following activity analysis in automatic differentiation~\cite{activity,enzyme}, AutoAct marks a row as \emph{active} if it may depend on the noisy actions. Tracking individual rows distinguishes context from action even when the model packs both into one tensor.
\looseness=-1 Let \(\mathcal D_{k,\ell}\) be the set of active rows entering layer \(\ell\) at step \(k\). Token-wise operations with fixed conditioning preserve this set. In joint self-attention, an output row can depend on the actions through its own query or through a visible key or value. Writing \(M^{(\ell)}_{ij}=1\) for a visible key, the active set becomes
\begin{equation}
\mathcal D_{k,\ell+1}
=
\mathcal D_{k,\ell}
\cup
\left\{
i\;\middle|\;
\exists j\in\mathcal D_{k,\ell},\;
M^{(\ell)}_{ij}=1
\right\}.
\label{eq:propagate}\end{equation}
\looseness=-1 At the next denoising step, carried rows inherit activity from their corresponding output rows, and the action-input rows are seeded again. Let \(\mathcal S\) denote the action-input rows, \(\mathcal R\) the carried rows under the same indexing, and \(L\) the number of layers. Then
\begin{equation}
\mathcal D_{k+1,0}
=
\mathcal S\cup\bigl(\mathcal R\cap\mathcal D_{k,L}\bigr),
\qquad
\mathcal D_{0,0}=\mathcal S.
\label{eq:carry}\end{equation}

\looseness=-1 For a fixed layout and sequence of layer masks, AutoAct repeats propagation across steps and certifies whole-context freezing once step-input activity stabilizes and all context rows remain inactive. If activity reaches the context, it reports the first affected layer and active row counts per group. On OpenWAM-1.3B, the one-way mask leaves all 1,440 video rows inactive, whereas the mutual mask activates 960 of them at layer~0, ruling out a whole-video freeze, as Fig.~\ref{fig:overview}(a) shows. An eager wrapper splits active and inactive segments automatically, while per-family CUDA Graph executors verify the runtime mask.

\subsection{FC-VJP: Frozen-Context VJP}

\looseness=-1 We first consider a model configuration in which the entire context is certified action-independent. Equation~\eqref{eq:rtc} requires a VJP through the denoiser with respect to the noisy action input. At step \(k\), let \(\mathcal V_k\) collect the context keys and values read by the action stream across all backbone layers. Viewing these values as explicit inputs to the action-side velocity computation, the chain rule gives
\begin{equation}
\frac{d v_\theta}{d x_k}
=
\left.\frac{\partial v_\theta}{\partial x_k}\right|_{\mathcal V_k}
+
\frac{\partial v_\theta}{\partial\mathcal V_k}
\frac{\partial\mathcal V_k}{\partial x_k}.
\label{eq:chain}\end{equation}
Proposition~\ref{prop:independence} makes the second term zero. Substituting into Eq.~\eqref{eq:rtc}, the guidance VJP becomes
\begin{equation}
g_k
=
e_k-\sigma_k
\left(
\left.\frac{\partial v_\theta}{\partial x_k}\right|_{\mathcal V_k}
\right)^\top e_k,
\label{eq:frozen}\end{equation}
where \(e_k\) is the weighted residual at step \(k\). FC-VJP thus evaluates the original guidance by treating current context keys and values as constants during differentiation while still recomputing them at every step.

\looseness=-1 Whereas Driess et al.\ detach backbone keys and values during VLA training~\cite{driesski}, Proposition~\ref{prop:independence} certifies when detachment preserves the inference-time action VJP. Stop-gradient (SG) alone leaves the packed attention layout unchanged, so its backward kernel still traverses context queries. FC-VJP therefore splits attention by query row, running the context call outside autograd:
\begin{equation}
O^c
=
\operatorname{Attn}
\left(Q^c,K^c,V^c;M_{cc}\right).
\label{eq:context-call}\end{equation}
The action call reads the detached context keys and values:
\begin{equation}
O^a
=
\operatorname{Attn}
\left(
Q^a,[\bar K^c;K^a],[\bar V^c;V^a];M_{a\cdot}
\right),
\label{eq:action-call}\end{equation}
where bars denote detached tensors, \(M_{cc}\) selects context-query/context-key entries, and \(M_{a\cdot}\) selects the original action-query rows. Each query retains its exact visible keys, values, and softmax normalization, while backpropagation visits only action-query rows, and the two calls can run on separate streams.

\subsection{XSO: Overlap Across Denoising Steps}\label{sec:xso}

\looseness=-1 Let \(C(k)\) denote the context forward pass and video-latent update, and \(A(k)\) the action forward pass, guidance VJP, and Euler update. Within-step pipelining lets each action layer start once the corresponding video layer produces its keys and values~\cite{realtimewam}, but it still holds \(C(k+1)\) idle until \(A(k)\) completes even after \(z_{k+1}\) is ready.

\looseness=-1 By Proposition~\ref{prop:independence}, the two chains interact only through the context keys and values \(\mathcal V_k\):
\begin{equation}
z_{k+1}=f^{c}_k(z_k),\qquad
x_{k+1}=f^{a}_k\bigl(x_k,\mathcal V_k(z_k)\bigr),
\label{eq:chains}\end{equation}
where \(f^{c}_k\) and \(f^{a}_k\) denote \(C(k)\) and \(A(k)\). Because there is no dependency from \(A(k)\) to \(C(k+1)\), XSO overlaps \(A(k)\), including its guidance VJP, with \(C(k+1)\). Fig.~\ref{fig:overview}(c) shows this overlap, which applies at all \(K-1\) internal step boundaries after \(C(0)\) initializes the chunk and before \(A(K-1)\) completes it.

\looseness=-1 The two chains execute as static-buffer CUDA Graphs on separate CUDA streams, with \(A(k)\) enqueued before \(C(k+1)\) and no host synchronization. Stream order preserves \(C(k)\to C(k+1)\) and \(A(k)\to A(k+1)\), while CUDA events enforce key/value availability \(C(k)\to A(k)\). Each layer alternates between two key/value buffer slots. While \(A(k)\) reads one slot, \(C(k+1)\) writes the other, with event \(A(k)\to C(k+2)\) preventing overwrite until \(A(k)\) finishes. Each action step thus reads the exact context of serial FC-VJP. On OpenWAM-1.3B, where actions read through the final video layer and leave within-step pipelining waiting 11\,ms per boundary, XSO reduces guided latency by 6.4--10.4\% over within-step pipelining across four configurations on RTX PRO 6000. Flex-$\pi$ performs similarly because its action chain reads only middle context layers, leaving a 19\,ms intra-step overlap window across the final seven video layers.

\begin{figure}[!t]
\centering
\includegraphics[width=\linewidth]{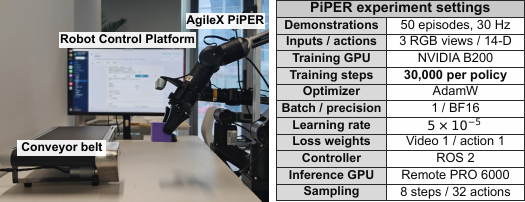}
\caption{Dual-arm AgileX PiPER platform and Phoenix-MWA training configuration. Each policy is fine-tuned for 30,000 steps on NVIDIA B200 GPUs.}
\label{fig:setup}
\end{figure}

\subsection{CAP: Contention-Aware Prediction}

\looseness=-1 Let \(P\) denote chunk preamble time and \(T_C(k)\), \(T_A(k)\) the standalone durations of \(C(k)\) and \(A(k)\). For the step-level dependency graph in Section~\ref{sec:xso}, where $A(k)$ starts after $C(k)$ completes, the critical path gives a lower bound on completion time
\begin{equation}
T^\star
=
P+\max_{0\leq k<K}
\left[
\sum_{j=0}^{k}T_C(j)
+
\sum_{j=k}^{K-1}T_A(j)
\right],
\label{eq:bound}\end{equation}
attained on independent resources with unrestricted lookahead. Under double buffering on a shared GPU, concurrent units advance at fractions \(r_C\) and \(r_A\) of standalone speed until one finishes and the remaining work completes at full speed. Writing \(T_C=T_C(k)\) and \(T_A=T_A(k-1)\) for each overlapped pair \((C(k),A(k-1))\), CAP estimates pair duration as
\begin{equation}
\tau_k=
\begin{cases}
T_C+(1-r_C)\dfrac{T_A}{r_A},
&
\dfrac{T_A}{r_A}\leq\dfrac{T_C}{r_C},
\\[7pt]
T_A+(1-r_A)\dfrac{T_C}{r_C},
&
\dfrac{T_A}{r_A}>\dfrac{T_C}{r_C},
\end{cases}
\label{eq:model}\end{equation}
corresponding to the action or context unit finishing first. Summing over the chunk gives \(\hat T=P+T_C(0)+\sum_{k=1}^{K-1}\tau_k+T_A(K-1)\), where \(\rho_{\mathrm{eff}}=(T_A/r_A)/(T_C/r_C)\) identifies whether context (\(\rho_{\mathrm{eff}}\leq1\)) or action (\(\rho_{\mathrm{eff}}>1\)) limits overlap. For model-specific calibration, we estimate contention rates from two denoising steps and hold them fixed for latency prediction.

\endgroup

\setlength{\textfloatsep}{5pt plus 1pt minus 1pt}
\setlength{\floatsep}{5pt plus 1pt minus 1pt}
\setlength{\intextsep}{5pt plus 1pt minus 1pt}
\setlength{\abovecaptionskip}{2.5pt}

\section{Evaluation}

\begin{figure}[!t]
\centering
\localcaption{table}{Median BF16 chunk latency over two CUDA Graph replays of 100 requests. Parentheses give speedup over RTC on the same GPU.}
\label{tab:latency}
\footnotesize\setlength{\tabcolsep}{.57pt}\renewcommand{\arraystretch}{1.04}
\begin{tabular*}{\columnwidth}{@{\extracolsep{\fill}}l*{6}{c}@{}}
\toprule
& \multicolumn{2}{c}{Naive async~\cite{rtc}} & \multicolumn{2}{c}{RTC~\cite{rtc}} & \multicolumn{2}{c}{\textbf{This work}}\\
\cmidrule(lr){2-3}\cmidrule(lr){4-5}\cmidrule(l){6-7}
Model & PRO 6000 & H800 & PRO 6000 & H800 & PRO 6000 & H800\\
\midrule
OpenWAM-1.3B~\cite{openwam} & 756\,ms & 852\,ms & 1420\,ms & 1489\,ms & \textbf{745\,ms} & \textbf{872\,ms}\\[-.6pt]
 &  &  &  &  & (1.91\x{}) & (1.71\x{})\\
OpenWAM-5B~\cite{openwam} & 348\,ms & 364\,ms & 729\,ms & 750\,ms & \textbf{356\,ms} & \textbf{416\,ms}\\[-.6pt]
 &  &  &  &  & (2.05\x{}) & (1.81\x{})\\
EWAM~\cite{ewam} & 401\,ms & 470\,ms & 849\,ms & 941\,ms & \textbf{405\,ms} & \textbf{499\,ms}\\[-.6pt]
 &  &  &  &  & (2.10\x{}) & (1.88\x{})\\
Phoenix-MWA~\cite{phoenix} & 496\,ms & 540\,ms & 953\,ms & 1047\,ms & \textbf{457\,ms} & \textbf{544\,ms}\\[-.6pt]
 &  &  &  &  & (2.09\x{}) & (1.92\x{})\\
Flex-$\pi$~\cite{flexpi} & 372\,ms & 409\,ms & 879\,ms & 901\,ms & \textbf{366\,ms} & \textbf{429\,ms}\\[-.6pt]
 &  &  &  &  & (2.40\x{}) & (2.10\x{})\\
\bottomrule
\end{tabular*}
\par\medskip
\centering
\includegraphics[width=\linewidth]{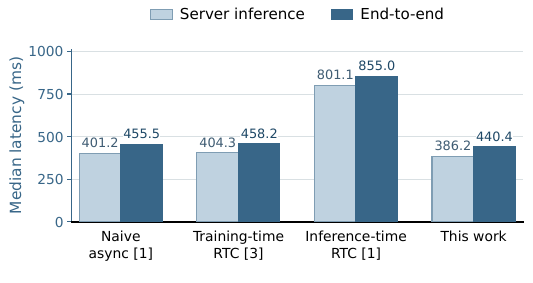}
\localcaption{figure}{Median server and end-to-end latency on dual-arm PiPER at 30\,Hz without action blending. We pooled two 60\,s runs for inference-time RTC. Each other mode ran once for 60\,s.}
\label{fig:norm}
\end{figure}

\compactsub{Setup}
\looseness=-1 \textbf{WAM checkpoints.} We evaluated RoboTwin~2.0~\cite{robotwin} checkpoints of OpenWAM~\cite{openwam} (Wan2.1-VACE-1.3B and Wan2.2-5B), Phoenix-MWA~\cite{phoenix}, Flex-$\pi$~\cite{flexpi} and EWAM~\cite{ewam}. All update video context at every step under the one-way visibility of Eq.~\eqref{eq:block}. The \emph{naive async} baseline~\cite{rtc} generates each chunk without conditioning on the previous chunk as an action prefix. Our reference implementation of inference-time RTC agrees with Algorithm~1 of~\cite{rtc} within $4.7\times10^{-16}$ in 144 tests. Within each model, the methods share the checkpoint and denoising schedule. The RTC-guided methods use $\beta=5$ and the same chunking parameters, $(H,s,d)=(32,16,8)$, or $(16,8,4)$ for EWAM. For Table~\ref{tab:latency}, we rotate methods over $5$ tasks, $4$ scenes per task and $5$ consecutive requests per scene without velocity caching or step skipping. Table~\ref{tab:latency} reports results on the RTX PRO 6000 Blackwell and H800 PCIe.

\looseness=-1 \textbf{Robot policies.} On the PiPER setup in Fig.~\ref{fig:setup}, we collected 50 three-view demonstrations at 30\,Hz with 14-D joint and gripper actions. Both Phoenix-MWA policies use the same initialization, 59,631 training windows and 2,446 validation windows. We fine-tuned each for 30,000 BF16 steps on NVIDIA B200 hardware at batch size one, following the released Phoenix-MWA recipe~\cite{phoenix}. Training-time RTC is trained on clean prefixes of up to ten actions. The naive async baseline, inference-time RTC and SwiftRTC share the ordinary task checkpoint.

\compactsub{Correctness}
\looseness=-1 In deterministic FP32 eager execution, \fc{} matched joint RTC bitwise on 400 requests across OpenWAM-1.3B, Phoenix-MWA, Flex-$\pi$ and EWAM. SwiftRTC matched serial \fc{} bitwise on 500 requests for stepwise guidance, video predictions and final actions. On H800, SwiftRTC also matched serial \fc{} bitwise on all five configurations. On RTX PRO 6000, median BF16 relative action $L_2$ errors were 0.15--0.25\% for SwiftRTC versus RTC and 0\%--0.23\% between RTC runs (zero for OpenWAM-5B and EWAM). We matched RoboTwin scenes, seeds, instructions and delays across methods. SwiftRTC and RTC succeeded in 114/117 and 110/117 OpenWAM trials and 84/100 and 85/100 Phoenix-MWA trials (exact McNemar $p=0.13$ and $1.00$). RTC repeats shifted success by $-1.7$ and $+5.0$ points.

\compactsub{Execution}\label{sec:latency}
\looseness=-1 \textbf{AutoAct certification.} AutoAct certifies the one-way OpenWAM-1.3B mask in one iteration, rejects mutual masks and masks that let video read actions for whole-video freezing, and finds EWAM video and vision--language rows inactive. Both eager splits match joint RTC bitwise (120 FP32 guidance vectors, 12 chunks each, zero fallbacks). A one-line wrapper per model recovers 73\% and 90\% of the savings of specialized eager code (73 and 91 lines), giving 1.24\x{} and 1.38\x{} over joint eager RTC in BF16.

\looseness=-1 \textbf{Cross-GPU and SM-limited scaling.} Across all five configurations, SwiftRTC accelerates RTC by 1.91--2.40\x{} on RTX PRO 6000 and 1.71--2.10\x{} on H800 (Table~\ref{tab:latency}). On OpenWAM-1.3B, the steady-state memory footprint bound drops from 21.0 to 18.3\,GiB (17.4\,GiB without guidance) and four-step latency falls from 0.686 to 0.426\,s. Under 50\% or 30\% MPS SM caps, which emulate shared or resource-constrained onboard GPUs, both OpenWAMs retain 1.78--2.20\x{} speedup. On H800, XSO saves 7.1--16.2\% over serial \fc{}, including a drop from 496 to 416\,ms on OpenWAM-5B. Against within-step pipelining~\cite{realtimewam}, four configurations gain 6.4--10.4\% and Flex-$\pi$ ties ($-0.2\%$). Without guidance, Phoenix-MWA's 10.4\% gain becomes a 2.4\% slowdown. On an RTX 6000 Ada, OpenWAM-1.3B gains 1.68\x{} over RTC and saves 3.2\% over serial \fc{} (20 requests, one process per method group).

\looseness=-1 \textbf{Optimization breakdown.} On RTX PRO 6000, guided latency ranges from 7.9\% below to 2.4\% above the naive async baseline in Table~\ref{tab:latency}. SwiftRTC outpaces naive async on three models because splitting attention and overlapping steps also hides forward-pass action latency that the coupled baseline executes serially. Compared with inference without guidance using the same split and overlap, guidance adds only 4.4--8.3\% on four configurations and 23.1\% on OpenWAM-5B. Detaching context keys and values, splitting queries, and XSO successively save 341, 188 and 146\,ms on OpenWAM-1.3B, as shown in Fig.~\ref{fig:overview}(b). Splitting and XSO together yield 1.33--1.58\x{} on RTX PRO 6000 and 1.24--1.37\x{} on H800 over detachment alone.

\begin{table}[!t]
\centering
\caption{Dual-arm PiPER at 30\,Hz. A check in the last row indicates a positive median buffer margin.}
\label{tab:rtccomparison}
\footnotesize\setlength{\tabcolsep}{2pt}\renewcommand{\arraystretch}{1.14}
\begin{tabular*}{\linewidth}{@{\extracolsep{\fill}}lcccc@{}}
\toprule
 & \shortstack{Naive\\async~\cite{rtc}} & \shortstack{Training-time\\RTC~\cite{rtctrain}} & \shortstack{Inference-time\\RTC~\cite{rtc}} & \textbf{This work}\\
\midrule
Chunk continuity & \no & \yes & \yes & \yes \\
No prefix retraining & \yes & \no & \yes & \yes \\
Meets 30\,Hz deadline & \yes & \yes & \no & \yes \\
\bottomrule
\end{tabular*}
\end{table}

\compactsub{Action-buffer deadlines}
\looseness=-1 \textbf{Control loop.} The PiPER controller issues one command every 33.3\,ms (30\,Hz). The client sends three padded $224\times224$ JPEGs and joint and gripper states to an RTX PRO 6000. Phoenix-MWA resizes the images to $256\times256$ and returns 32 actions after eight BF16 steps. All four modes use the same command limits and request rule. We index each chunk from its observation tick and skip elapsed actions on adoption. Thus the current offset $s$ includes the inference delay. We request the next chunk at the first tick with $s\geq 8$ and no request in flight. The new chunk is on time if the delay from request to adoption is at most $32-s$ ticks. Training-time RTC uses CUDA Graphs and prefixes of up to ten actions.

\looseness=-1 \textbf{Inference latency.} Fig.~\ref{fig:norm} compares runs without action blending (median estimated network round trip 47\,ms). We measure end-to-end latency from the start of observation capture until the client receives the new chunk. On the same checkpoint, SwiftRTC reduced median server latency from 801.1 to 386.2\,ms and median end-to-end latency from 855.0 to 440.4\,ms relative to inference-time RTC. Naive async and training-time RTC had median end-to-end latencies of 455.5 and 458.2\,ms, respectively. Both met all deadlines, while SwiftRTC occasionally exhausted its buffer (Fig.~\ref{fig:timeline}(c)). For SwiftRTC, the median request offset was $s=14$, leaving 18 ticks (599\,ms). The median buffer margin (budget minus measured delay) was $-20$ ticks for inference-time RTC and $+4$ for each other mode.

\begin{figure}[!t]
\centering
\includegraphics[width=\linewidth]{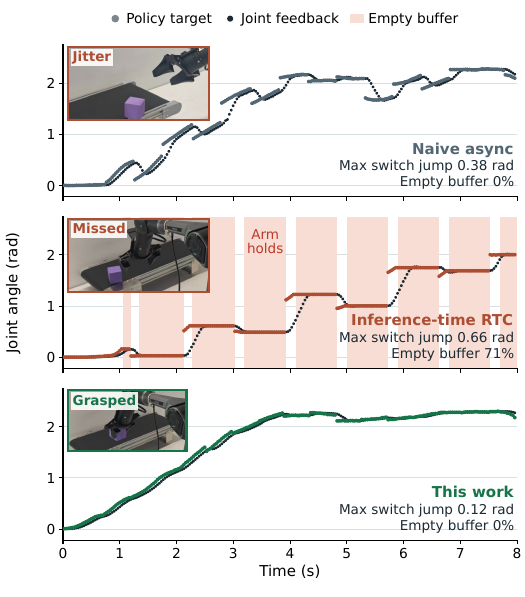}
\caption{Right-arm joint J2 during a reach under naive async~\cite{rtc}, inference-time RTC~\cite{rtc} and SwiftRTC at 30\,Hz. Each inset illustrates the behavior observed with the corresponding method. Max switch jump is the largest target change at a chunk switch.}
\label{fig:motion}
\end{figure}

\begin{figure}[!t]
\centering
\includegraphics[width=\linewidth]{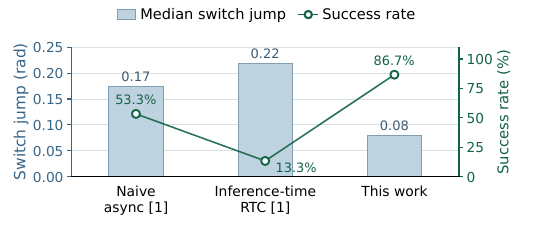}
\caption{Median switch jump and conveyor task success rate under naive async~\cite{rtc}, inference-time RTC~\cite{rtc} and SwiftRTC, 15 trials per mode.}
\label{fig:grasp}
\end{figure}

\textbf{Conveyor grasps.} In Fig.~\ref{fig:grasp}, the three methods used the same task checkpoint, low belt-speed setting, command limits and chunk-switching rule, with action blending disabled. In 15 trials per method, SwiftRTC transferred the moving block to the table in 86.7\% of cases, versus 53.3\% for naive async and 13.3\% for inference-time RTC. Naive async sometimes knocked the block off the belt at chunk switches, while buffer underruns stalled inference-time RTC mid-reach. In the first 8\,s shown in Fig.~\ref{fig:motion} (240 ticks at 30\,Hz), the naive async target reverses by more than 0.05\,rad at seven of 15 switches, inference-time RTC holds its last target for 170 ticks, and SwiftRTC has no empty-buffer holds.

{\small\textbf{Two-step denoising.} We replayed 20 synthetic PiPER requests twice at 2 and 8 BF16 steps on RTX PRO 6000. SwiftRTC reached its lowest median server latency at 2 steps (155.8\,ms vs.\ 250.6\,ms for RTC, 1.61\x{}).\par}

\looseness=-1 \textbf{RoboTwin deadlines.} We timed observation to chunk arrival over 60 episodes on three tasks, including separate-GPU rendering and readback. Baselines use their fastest tested paths, including \texttt{torch.compile}. At 60\,ms, 16 actions cover 960\,ms. RTC needs 1.36\,s (minimum period 85.2\,ms). Compiled \fc{} met 613/613 deadlines (median 888\,ms, maximum 949\,ms, minimum slack 11\,ms). SwiftRTC met 690/690 deadlines (median 817\,ms, p95 837\,ms, maximum 877\,ms, slack 83\,ms) and 629/629 at 56\,ms (maximum 882\,ms against an 896\,ms budget). Inverse kinematics failures in the simulator terminated 10 of 60 episodes early at 60\,ms, and one episode ended on a missed actuation deadline.

\compactsub{Latency prediction}
\looseness=-1 On RTX PRO 6000, CAP predicts latency with and without RTC guidance within 0.9\% from two calibration steps of six requests. Transferring rates calibrated on OpenWAM and EWAM ($r_C=0.84,r_A=0.49$) yields 4.1\%, 2.4\% and 2.0\% guided error on OpenWAM-5B, Phoenix-MWA and Flex-$\pi$ (0.2\%, 0.9\% and 1.1\% without guidance). With local calibration, context limits overlap on OpenWAM-1.3B and EWAM ($\rho_{\rm eff}=0.85$ and $0.68$). On OpenWAM-5B, $r_C=0.821$ and $r_A=0.554$ shift the bottleneck to the action chain ($0.87\to1.29$). Measured latencies exceed Eq.~\eqref{eq:bound} by 7\%, 13\% and 33\%, while assuming constant slowdown overpredicts latency by 19\%. Recalibrating under 50\% and 30\% MPS SM limits brings both OpenWAMs within 0.7\%. On RTX 6000 Ada and H800, calibrating with two steps of six requests at 1,440 tokens yields maximum absolute percentage errors of 3.2\% and 6.3\% with and without guidance, compared with 8.2\% and 15.3\% under a constant-slowdown baseline.

\section{Related Work and Discussion}
\looseness=-1 \textbf{Chunk continuity.} Training-time RTC learns to continue an action prefix~\cite{rtctrain} and led six methods in the Motubrain study~\cite{motubrain}. DiscreteRTC unmasks discrete actions~\cite{discretertc}, and FreeBar uses a closed-form correction~\cite{freebar}. The Jacobian-free RTC variant evaluated by Hiraoka et al.~\cite{hiraoka} replaces $J^\top e$ in Eq.~\eqref{eq:rtc} with $e$. This substitution can change the direction of the correction. SwiftRTC retains the full product $J^\top e$. When video features are independent of the noisy action inputs, the video term in Eq.~\eqref{eq:chain} vanishes, so FC-VJP computes the same update using Eq.~\eqref{eq:frozen}.

\looseness=-1 \textbf{Video computation.} Fast-WAM trains with video but skips future-video prediction at inference~\cite{fastwam}. Our checkpoints update video features at every step. Driess et al.\ detach backbone keys and values to control parameter gradients during training~\cite{driesski}. FC-VJP preserves these visual inputs and omits video queries from the backward kernel when their action independence is certified. Mutual visibility in OpenWAM-$\alpha$~\cite{openwam} limits which rows qualify.

\looseness=-1 \textbf{Inference scheduling.} Lv et al.~\cite{realtimewam} pipeline video and action layers within a step. Liu et al.~\cite{liurt} overlap observation processing with prediction and reuse tokens. XSO overlaps action backpropagation with the next video step. InternW0-$\Delta$~\cite{internw0} encodes context once per chunk. Patch pipelines reuse earlier activations~\cite{distrifusion,pipefusion}. SwiftRTC uses same-step video keys and values.

\begingroup\interlinepenalty=10000
\section{Conclusion}
\looseness=-1 SwiftRTC exploits the independence of evolving video features from guided actions. AutoAct traces activity~\cite{activity,enzyme} through attention rows~\cite{flash2} to certify which video rows are action-independent. When the full stream is independent, FC-VJP restricts attention backpropagation to action queries and XSO overlaps it with the next video step. Together they preserve the original RTC update and accelerate guided inference by 1.71--2.40\x{} across four WAM families on two GPUs. On dual-arm PiPER at 30\,Hz, SwiftRTC cut median end-to-end latency from 855.0 to 440.4\,ms on the same task checkpoint. In separate conveyor trials, SwiftRTC achieved 86.7\% success, versus 53.3\% for naive async and 13.3\% for inference-time RTC.

\par\endgroup

\end{document}